\documentclass[conference]{IEEEtran}
\usepackage{amsmath,amssymb,graphicx,cite,url,booktabs}
\begin{document}
\title{Joint Adversarial and Contrastive Debiasing of Clinical Diagnostic-Code Text for Gender and Ethnicity}
\author{\IEEEauthorblockN{Ankita Agarwal}}
\maketitle

\begin{abstract}
Machine-learning models trained on electronic health records can inherit and amplify demographic disparities present in the data, raising concerns when such models inform clinical decisions. We present a method that removes demographic information from a text classifier trained on patient diagnostic codes to predict length of stay, while aiming to preserve its predictive utility. Our approach combines two complementary mechanisms in a single objective: adversarial representation learning, in which auxiliary networks attempt to recover protected attributes from the encoder representation, and a fairness-aware supervised contrastive loss that discourages the encoder from clustering patients by demographic group. Crucially, we assign an independent adversarial weight to each protected attribute, allowing gender and ethnicity bias---which differ in difficulty and prevalence---to be mitigated at different strengths. On a controlled synthetic benchmark of 2,500 patients with injected demographic bias, the method reduces the equalized-odds gap for gender from 0.43 to 0.07 and for ethnicity (Hispanic vs.\ non-Hispanic) from 0.32 to 0.03, while the weighted F1 of length-of-stay prediction declines from 0.60 to 0.44. The independent-weight formulation recovers single-attribute, joint, and no-adversary configurations as special cases, and an explicit accuracy--fairness selection criterion identifies the preferred operating point.
\end{abstract}

\section{Introduction}
Predictive models built on electronic health records (EHRs) are increasingly proposed for tasks such as risk stratification, utilization forecasting, and triage. Because these models learn from historical care patterns, they can reproduce or magnify existing disparities in access and treatment across demographic groups \cite{obermeyer,chen}. A model that attains high average accuracy may still allocate errors unevenly---for example, systematically over- or under-predicting an outcome for one sex or ethnic group. In clinical settings, such disparate error rates can translate into unequal care.

Length of stay is one such outcome, with direct implications for patient cost and hospital resource allocation. Topic modeling has been used to uncover themes in the clinical notes of patients admitted for heart failure \cite{agarwal22}, and themes mined from their diagnostic codes and procedure reports have been used to predict length of stay \cite{agarwal23}.

A large fraction of structured EHR signal is encoded as diagnostic and procedure codes (e.g., ICD-10, CPT). When these codes are concatenated into a sequence and consumed by a text encoder such as BERT \cite{bert}, the encoder can learn to represent not only clinically relevant information but also latent demographic structure, because certain codes correlate with sex or ethnicity. The model may then rely on these proxies, producing biased predictions even when protected attributes are never given as explicit inputs.

This paper addresses the problem of training a diagnostic-code text classifier of length of stay that is accurate yet does not encode two protected attributes, \emph{gender} and \emph{ethnicity}, simultaneously. We make three contributions. First, we combine adversarial representation learning \cite{ganin,zhang} with a supervised contrastive loss \cite{khosla}, which we make fairness-aware, in a single training objective, so that demographic information is both actively removed (by the adversaries) and discouraged as a shortcut for organizing the representation (by the contrastive term). Second, we assign each protected attribute its own adversarial weight, recognizing that gender and ethnicity bias are rarely equally difficult to remove; this single change makes single-attribute, joint, and baseline training special cases of one framework. Third, we provide an explicit model-selection criterion that trades off predictive performance against fairness for each attribute independently, and we evaluate the method on a controlled benchmark in which the bias is known by construction.

\section{Related Work}
\textbf{Fairness criteria.} Group-fairness notions formalize what it means for a classifier to treat groups equitably. Demographic parity requires equal positive-prediction rates across groups, whereas equalized odds \cite{hardt} requires equal true-positive and false-positive rates conditional on the ground-truth label. In clinical settings, equalized odds is one way to require equal performance across groups, although the appropriate criterion depends on the clinical context and enforcing it can reduce accuracy for some groups \cite{rajkomar}. Unlike demographic parity, it permits the model to track real differences in outcome prevalence \cite{hardt}.

\textbf{Adversarial debiasing.} Adversarial training pits a model against an auxiliary network. Domain-adversarial training uses this to learn features from which an input's domain cannot be told apart \cite{ganin}, while Zhang et al.\ train an adversary to predict a protected attribute from the predictor's output \cite{zhang}. We apply an adversary to the encoder representation, as in the former, to predict protected attributes, as in the latter. Operating on the representation is attractive because it can be combined with any downstream classifier head.

\textbf{Contrastive learning.} Supervised contrastive learning \cite{khosla} pulls together representations of examples sharing a label and pushes apart those with different labels. Recent work has explored fairness-oriented contrastive objectives that additionally discourage representations from aligning with sensitive attributes \cite{park}. We adopt a reweighting that downweights positive pairs sharing a protected attribute, encouraging the encoder to form outcome-coherent clusters that bridge demographic groups.

\textbf{Fairness in clinical NLP.} Prior work has documented demographic disparities in the performance of models applied to clinical and psychiatric notes \cite{chen}, and adversarial learning offers a general route to mitigating such bias \cite{zhang}. Debias-CLR \cite{debiasclr} applies contrastive learning to heart-failure patient data, including diagnostic codes and procedure reports, training separate frameworks to debias for gender and for ethnicity. Our work differs by handling both attributes in one model with independent control and by combining adversarial and contrastive signals on diagnostic-code text.

\section{Methods}
\subsection{Problem setup}
Each patient is represented by a string of diagnostic and procedure codes $x$, a binary length-of-stay label $y\in\{0,1\}$ (1 = prolonged stay), and two binary protected attributes: gender $g\in\{0,1\}$ (1 = female) and ethnicity $e\in\{0,1\}$ (1 = Hispanic). We seek an encoder $f$ and classifier $c$ such that $c(f(x))$ predicts $y$ accurately while $f(x)$ retains as little information about $g$ and $e$ as possible.

\subsection{Architecture}
A BERT encoder (\texttt{bert-base-uncased}, inputs truncated to 128 tokens) maps the tokenized code sequence to a 768-dimensional pooled representation. After dropout (0.1), a projection yields two outputs: a 324-dimensional hidden representation $h$ used by the classifier and the adversaries, and a 128-dimensional $\ell_2$-normalized projection $z$ used only by the contrastive loss. As in supervised contrastive learning \cite{khosla}, that loss is computed on a normalized projection; unlike that design, our classifier reads the hidden layer $h$ of the projection and is trained jointly with it. The classifier $c$ is a linear head over $h$. Two adversaries $a_g$ and $a_e$, each a two-layer perceptron with 120 hidden units, attempt to predict $g$ and $e$ from $h$.

\subsection{Training objective}
The encoder and classifier minimize a composite objective that balances three terms,
\begin{equation}
\mathcal{L}=\mathcal{L}_{cls}+\mu\mathcal{L}_{con}-\lambda_g\mathcal{L}^{g}_{adv}-\lambda_e\mathcal{L}^{e}_{adv},
\label{eq:obj}
\end{equation}
where $\mathcal{L}_{cls}$ is cross-entropy on the length-of-stay label, $\mathcal{L}^{g}_{adv}$ and $\mathcal{L}^{e}_{adv}$ are the cross-entropy losses of the gender and ethnicity adversaries, and $\mathcal{L}_{con}$ is the contrastive term defined below. The negative signs implement the adversarial game: the encoder is rewarded when the adversaries perform poorly. The adversaries are trained on a separate step to minimize their own losses. The weights $\lambda_g$ and $\lambda_e$ independently control how strongly each attribute is suppressed; setting either to zero disables adversarial debiasing for that attribute.

\subsection{Fairness-aware contrastive loss}
For a batch of normalized projections $\{z_i\}$, the supervised contrastive loss treats samples sharing the outcome label as positives. We modify the positive weighting so that a positive pair $(i,p)$ that also shares a protected attribute is downweighted by a factor $\alpha<1$:
\begin{equation}
\mathcal{L}^{(i)}_{con}=\frac{-1}{\sum_p w_{ip}}\sum_{p\in P(i)}w_{ip}\log\frac{\exp(z_i\cdot z_p/\tau)}{\sum_{a\neq i}\exp(z_i\cdot z_a/\tau)},
\end{equation}
where $P(i)$ is the set of same-outcome positives, $\tau$ is a temperature, and $w_{ip}=\prod_{s\in\{g,e\}}(\alpha\ \text{if}\ s_i=s_p\ \text{else}\ 1)$. Pairs that share both protected attributes are downweighted most. Setting $\alpha=1$ recovers the standard supervised contrastive loss. This term discourages the encoder from forming clusters that coincide with demographic groups, complementing the adversarial signal.

\subsection{Class imbalance}
Because the Hispanic group is a minority, an unweighted ethnicity adversary can minimize its loss by always predicting the majority class, providing no useful gradient to the encoder. We therefore weight the ethnicity adversary's cross-entropy by inverse class frequency; the gender adversary, operating on a near-balanced attribute, uses unweighted cross-entropy.

\subsection{Optimization schedule}
Training proceeds in three phases. We first pretrain the encoder and classifier with $\mathcal{L}_{cls}+\mu\mathcal{L}_{con}$ for two epochs to obtain a useful representation. We then pretrain the adversaries on the frozen encoder for two epochs so they form competent opponents. Finally we alternate for 15 rounds, each with 20 adversary update batches followed by 20 encoder--classifier batches that optimize \eqref{eq:obj}. We use batches of 32 and the Adam optimizer, with learning rate $10^{-5}$ for BERT and $10^{-3}$ for all other layers. This staged schedule stabilizes the adversarial game, which can otherwise collapse if either side dominates early.

\subsection{Model selection}
Each candidate $(\lambda_g,\lambda_e)$ is scored by a combined criterion,
\begin{equation}
\text{score}=\text{F1}-\beta_g\,\text{EO}_g-\beta_e\,\text{EO}_e,
\label{eq:score}
\end{equation}
where F1 is the weighted F1 of length-of-stay prediction, EO is the equalized-odds gap (the sum of the absolute true-positive-rate and false-positive-rate differences between groups), and $\beta_g,\beta_e$ weight the two fairness objectives. The grid includes $(\lambda_g,\lambda_e)=(0,0)$, so a baseline without adversarial debiasing is always part of the comparison. This baseline still uses the fairness-aware contrastive loss.

\section{Experiments}
\subsection{Data}
Because demographic bias in real EHR data is confounded and difficult to quantify, we evaluate on a controlled synthetic benchmark in which the bias is known by construction. We generate 2,500 patients, each with a string of diagnostic and procedure codes drawn from a vocabulary of ICD-10-like and CPT-like tokens. The prevalence of prolonged length of stay is 0.57. Two demographic disparities are injected: female and Hispanic patients have elevated rates of prolonged stay, and a subset of codes are demographically leaky (e.g., obstetric codes for females, an interpreter-request flag for the Hispanic group), giving the encoder a textual proxy for each attribute. The Hispanic group constitutes 23\% of patients (a deliberately imbalanced minority); the female group is 52\%. Outcome-predictive codes are also injected so that a legitimate predictive signal coexists with the bias. We split the data 80/20 into training and validation, stratified jointly on outcome, gender, and ethnicity to preserve prevalence on both sides.

\subsection{Implementation}
The released notebooks implement the method with a BERT encoder. For the controlled experiments reported here we substitute a TF--IDF representation of the code tokens followed by a multilayer-perceptron encoder, keeping the adversarial and contrastive formulation, to isolate the effect of the debiasing method from the choice of text encoder. We use temperature $\tau=0.1$, contrastive weight $\mu=0.1$, and reweighting $\alpha=0.5$. We sweep $\lambda_g,\lambda_e\in\{0,1,3\}$ and report validation metrics averaged over two random seeds. Model selection uses $\beta_g=\beta_e=1$.

\subsection{Metrics}
We report weighted F1 for length-of-stay prediction and, for each protected attribute, the demographic-parity gap and the equalized-odds gap on the held-out validation set.

\section{Results}
\begin{table}[t]
\caption{Validation metrics at representative operating points. F1 is for length-of-stay prediction. EO denotes the equalized-odds gap (lower is fairer); DP the demographic-parity gap.}
\centering
\begin{tabular}{lccccc}
\toprule
Configuration & F1 & EO$_g$ & EO$_e$ & DP$_g$ & DP$_e$\\
\midrule
Baseline $(0,0)$ & 0.60 & 0.43 & 0.32 & 0.23 & 0.16\\
Gender only $(3,0)$ & 0.47 & 0.15 & 0.09 & 0.08 & 0.04\\
Ethnicity only $(0,3)$ & 0.47 & 0.17 & 0.05 & 0.09 & 0.02\\
Joint $(3,3)$ & 0.44 & 0.07 & 0.03 & 0.03 & 0.01\\
\bottomrule
\end{tabular}
\end{table}
\begin{figure}[t]
\centering\includegraphics[width=\columnwidth]{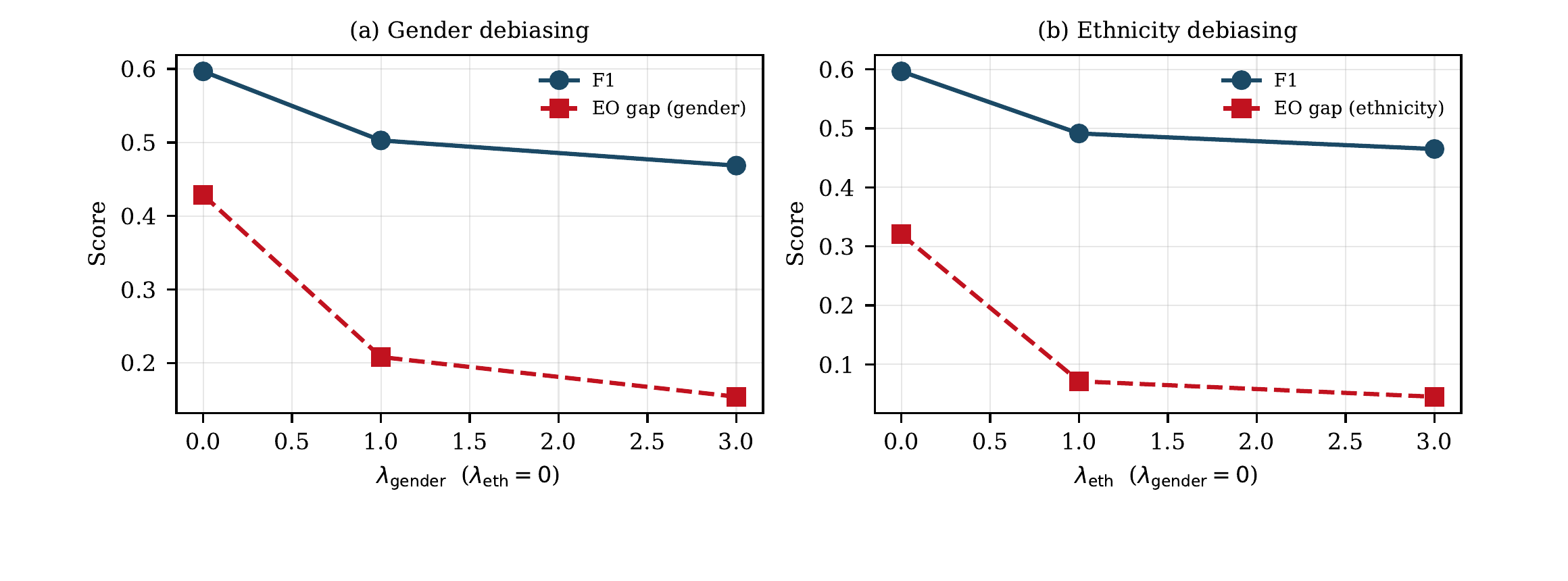}
\caption{Accuracy--fairness trade-off along single-attribute cuts. (a) Increasing the gender weight $\lambda_g$ (with $\lambda_e{=}0$) reduces the gender equalized-odds gap at an F1 cost. (b) The analogous cut for ethnicity. F1 is for length-of-stay prediction. Markers are means over two seeds.}
\end{figure}
\begin{figure}[t]
\centering\includegraphics[width=\columnwidth]{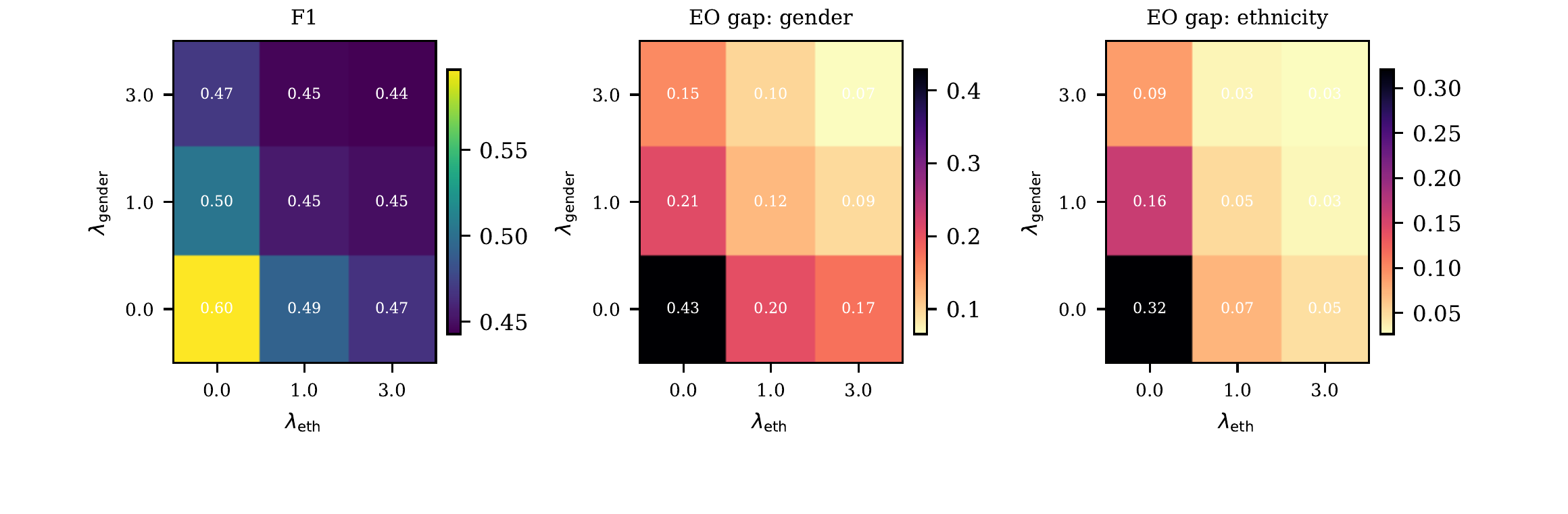}
\caption{Validation metrics over the $\lambda_g\times\lambda_e$ grid. Left: weighted F1 for length-of-stay prediction. Center: gender equalized-odds gap, governed mainly by $\lambda_g$ (vertical gradient). Right: ethnicity equalized-odds gap, governed mainly by $\lambda_e$ (horizontal gradient). Independent control allows each gap to be targeted separately.}
\end{figure}
\textbf{The method reduces both gaps substantially.} Table~I summarizes representative operating points. The baseline exhibits large disparities: an equalized-odds gap of 0.43 for gender and 0.32 for ethnicity. Joint debiasing at $(\lambda_g,\lambda_e)=(3,3)$ reduces these to 0.07 and 0.03 respectively---reductions of 85\% and 92\%---while weighted F1 falls from 0.60 to 0.44. The demographic-parity gaps follow the same trend, dropping from 0.23 to 0.03 (gender) and from 0.16 to 0.01 (ethnicity).

\textbf{Each attribute responds to its own weight.} Fig.~1 shows the trade-off along single-attribute cuts. Increasing $\lambda_g$ with $\lambda_e=0$ monotonically reduces the gender gap, and likewise for ethnicity. Notably, debiasing one attribute partially reduces the other's gap as well, because the two attributes are correlated through shared codes; however, the cross-effect is incomplete, which motivates independent control.

\textbf{Independent weights matter.} Fig.~2 presents the full $\lambda_g\times\lambda_e$ grid as heatmaps for F1 and the two equalized-odds gaps. The gender gap is governed primarily by $\lambda_g$ (vertical gradient) and the ethnicity gap by $\lambda_e$ (horizontal gradient), confirming that the two weights act on their intended attributes. Because the attributes differ in prevalence and leakage, reaching a target fairness level requires different weight combinations for each; a single shared weight could not reach the lower-left fairness region without over-penalizing one attribute. Under the selection criterion \eqref{eq:score} with equal fairness weights, the joint configuration $(3,3)$ attains the best score.

\section{Discussion}
The experiments support three claims. First, adding adversarial debiasing to the contrastive objective reduces measured bias on the synthetic benchmark by 85\% for gender and 92\% for ethnicity, with a predictable decline in predictive performance. Second, the accuracy cost is concentrated at the transition from no adversarial debiasing to mild debiasing, after which additional fairness gains are comparatively cheap---a pattern visible in Fig.~1. Third, assigning each attribute its own weight is not merely a convenience: the heatmaps show that the two gaps are controlled by largely separate axes, so a single shared weight cannot reach the same fairness frontier without sacrificing accuracy unnecessarily on the easier-to-debias attribute.

Several limitations temper these conclusions. The benchmark is synthetic; while it permits ground-truth bias to be known, absolute numbers will differ on real EHR data, and the F1 values here reflect the deliberately noisy label-generating process rather than achievable clinical accuracy. The method debiases each attribute marginally and does not explicitly target intersectional subgroups, such as Hispanic women; extending the framework with an intersectional adversary or subgroup-level fairness metric is a natural next step. Finally, reducing these particular group-fairness gaps does not by itself certify that a deployed system is fair or safe; fairness is context-dependent and requires domain and ethical review beyond the metrics optimized here.

\section{Conclusion}
We presented a joint adversarial and contrastive method for debiasing a diagnostic-code text classifier of length of stay with respect to gender and ethnicity simultaneously, using independent per-attribute weights and an explicit accuracy--fairness selection criterion. On a controlled benchmark with injected bias, the method reduced equalized-odds gaps by 85\% (gender) and 92\% (ethnicity) at a cost in predictive performance, and we showed that the two attributes are governed by largely independent weight axes.

\section*{Reproducibility}
The accompanying repository (\url{https://github.com/ankitaag1/adversarial-debiasing-contrastive}) contains three notebooks (joint, gender-only, and ethnicity-only). It does not include data: users supply a CSV with columns \texttt{diseaseproctrim} (code text), \texttt{Visits} (the binary outcome, here length of stay), \texttt{gender}, and \texttt{His} (ethnicity); the single-attribute notebooks need only their own attribute column. The notebooks use an 80/20 stratified split with seed 519. Their default grids are $\{0,1,3,5\}$ per attribute (joint) and $\{0,0.5,1,2,3,5,8\}$ (single-attribute). The synthetic-data generator and the TF--IDF variant used for the results reported here are not part of the repository.

\section*{Acknowledgment}
Claude, an AI system developed by Anthropic, was used to assist in drafting and revising the text of this manuscript. The author reviewed the content and takes full responsibility for it.

\end{document}